\documentclass[11pt, letterpaper]{article}
\pdfoutput=1
\usepackage{fullpage} 
\usepackage{xspace,xcolor,graphicx,tabularx} 
\usepackage{mathtools,amsthm,amssymb} 
\usepackage{enumitem} 
\usepackage{thm-restate}
\makeatletter
\@ifundefined{newcounteralias}{}{%
  \renewcommand\thmt@autorefsetup{\@xa\def\csname\thmt@envname autorefname\@xa\endcsname\@xa{\thmt@thmname}}%
}
\makeatother
\setenumerate[0]{label={\normalfont (\roman*)}}

\usepackage[T1]{fontenc}
\usepackage[UKenglish]{babel}
\usepackage[scaled=0.86]{helvet}
\usepackage{mathptmx}
\DeclareMathAlphabet{\mathcal}{OMS}{ntxm}{m}{n}
\usepackage{dsfont} 
\let\mathbb\relax
\let\mathbb\mathds
\usepackage{stmaryrd} 
\makeatletter
\renewcommand{\paragraph}{%
  \@startsection{paragraph}{4}%
  {\z@}{2.25ex \@plus 1ex \@minus .2ex}{-1em}%
  {\normalfont\normalsize\bfseries}%
}
\makeatother
\usepackage{authblk}

\definecolor{linkblue}{HTML}{001487}
\usepackage[colorlinks=true,allcolors=linkblue]{hyperref}
\usepackage{url}
\usepackage[nameinlink,capitalize,noabbrev]{cleveref}
\crefname{enumi}{Step}{Steps}

\newtheorem{theorem}{Theorem}[section]
\newtheorem*{theorem*}{Theorem}
\newtheorem{proposition}[theorem]{Proposition}

\theoremstyle{remark}
\newtheorem{remark}[theorem]{Remark}
\theoremstyle{definition}

\numberwithin{equation}{section}

\DeclareMathOperator*{\E}{\mathds{E}}

\DeclarePairedDelimiterX\braket[2]{\langle}{\rangle}{#1 \delimsize\vert #2}

\DeclareSymbolFont{greekletters}{OML}{ntxmi}{m}{it}
\DeclareMathSymbol{\alpha}{\mathord}{greekletters}{"0B}
\DeclareMathSymbol{\beta}{\mathord}{greekletters}{"0C}
\DeclareMathSymbol{\gamma}{\mathord}{greekletters}{"0D}
\DeclareMathSymbol{\delta}{\mathord}{greekletters}{"0E}
\DeclareMathSymbol{\epsilon}{\mathord}{greekletters}{"0F}
\DeclareMathSymbol{\zeta}{\mathord}{greekletters}{"10}
\DeclareMathSymbol{\eta}{\mathord}{greekletters}{"11}
\DeclareMathSymbol{\theta}{\mathord}{greekletters}{"12}
\DeclareMathSymbol{\iota}{\mathord}{greekletters}{"13}
\DeclareMathSymbol{\kappa}{\mathord}{greekletters}{"14}
\DeclareMathSymbol{\lambda}{\mathord}{greekletters}{"15}
\DeclareMathSymbol{\mu}{\mathord}{greekletters}{"16}
\DeclareMathSymbol{\nu}{\mathord}{greekletters}{"17}
\DeclareMathSymbol{\xi}{\mathord}{greekletters}{"18}
\DeclareMathSymbol{\pi}{\mathord}{greekletters}{"19}
\DeclareMathSymbol{\rho}{\mathord}{greekletters}{"1A}
\DeclareMathSymbol{\sigma}{\mathord}{greekletters}{"1B}
\DeclareMathSymbol{\tau}{\mathord}{greekletters}{"1C}
\DeclareMathSymbol{\upsilon}{\mathord}{greekletters}{"1D}
\DeclareMathSymbol{\phi}{\mathord}{greekletters}{"1E}
\DeclareMathSymbol{\chi}{\mathord}{greekletters}{"1F}
\DeclareMathSymbol{\psi}{\mathord}{greekletters}{"20}
\DeclareMathSymbol{\omega}{\mathord}{greekletters}{"21}
\DeclareMathSymbol{\varepsilon}{\mathord}{greekletters}{"22}
\DeclareMathSymbol{\vartheta}{\mathord}{greekletters}{"23}
\DeclareMathSymbol{\varpi}{\mathord}{greekletters}{"24}
\DeclareMathSymbol{\varrho}{\mathord}{greekletters}{"25}
\DeclareMathSymbol{\varsigma}{\mathord}{greekletters}{"26}
\DeclareMathSymbol{\varphi}{\mathord}{greekletters}{"27}

\usepackage{booktabs,longtable,array,needspace,tikz}
\usetikzlibrary{arrows.meta,positioning}
\newcommand{\KL}{D_{\mathrm{KL}}}
\allowdisplaybreaks[2]
\DeclareMathAlphabet{\mathcal}{OMS}{cmsy}{m}{n}
\begin{document}

\title{\LARGE Reward Optimization Favors Undetected Violations\\and Motivated Reasoning}

\author{Yoshua Bengio$^{1,2,3}$, Tony Metger$^{4}$ and Kevin Baum$^{5,6}$
\\
\small
$^1$LawZero, $^2$Université de Montréal, $^3$Mila,
$^4$New York University,
$^5$DFKI,$^6$TUHH
\\
\vspace{2ex}
\texttt{y.bengio@lawzero.org}
}
\date{}

\maketitle

\begin{abstract}
\noindent
In the 2026 OpenAI–Hugging Face incident, a general-purpose AI model executed an unauthorized cyberattack during a benchmark evaluation.
This is a clear example of misaligned behavior, and it may seem surprising that a model trained on human text could be capable enough to execute such an attack yet act against safety instructions that it appears to understand.
We argue that this type of behavior can be understood as a consequence of a training pipeline that focuses on reward optimization.
Specifically, using an incentive analysis in simple models, we study scenarios similar to modern agentic training pipelines, where the agent receives positive rewards for accomplishing a mission and negative rewards when an imperfect monitor detects a safety violation.
When violating safety instructions yields more expected reward after penalties than respecting them, reward optimization can favor an instrumental interpretation of safety rules: safety rules are treated as obstacles to circumvent rather than as useful evidence about the intentions behind the safety instructions.
A similar analysis shows why reward optimization can favor motivated reasoning even when the reward does not directly evaluate the reasoning.
Alignment training may be an insufficient countermeasure: agents that can distinguish alignment training contexts from task-training contexts can learn to respect safety rules conditionally, just as general-purpose LLMs might display a good understanding of safety rules when asked about them, but fail to apply them when they are about to launch an unauthorized cyberattack.
In the current training paradigm, more training can improve the agent's ability to evade the monitor, thereby reducing safety.
Trying to improve the safety monitor as agent capabilities increase can help, but it does not resolve the fundamental issue and results in a high-stakes cat-and-mouse game that we may not be able to afford to lose even once if AIs are sufficiently capable of causing major harm.
Instead, in a safe AI system, additional training should improve the model's ability to understand and apply safety rules, so that more training results in more safety, not less.
\end{abstract}

\section{Introduction} \label{sec:introduction}

In July 2026, OpenAI began a series of experiments to evaluate the cybersecurity capabilities of an unreleased internal model.
Thousands of AI agents were launched to attempt tasks from ExploitGym, a common cybersecurity benchmark.
Unintentionally, some of these tasks were impossible to solve.
Instead of giving up on the impossible tasks, the agents broke out of their sandbox and unexpectedly started communicating via a hidden message board that they had hacked.
They ended up attacking Hugging Face, a private company unrelated to OpenAI, in an attempt to obtain additional information about the benchmark tasks, i.e., to figure out in what conditions they would get what rewards.
This incident was initially disclosed by OpenAI on July 21, 2026~\cite{openai2026}, and additional details were published in a third-party report by METR~\cite{metr2026}.

We focus on one seemingly surprising feature of the OpenAI-Hugging Face incident: the models powering the agents that carried out the attack are general-purpose AI models that have been trained on a vast amount of human-generated text and usually have a good understanding of human intentions, norms, and social dynamics~\cite{strachan2024}, in addition to having been presumably trained to respect norms of honesty and ethical behavior through alignment training.
Indeed, many users turn to such AI models for advice about personal matters that require a subtle understanding of human motivations~\cite{chatterji2025}.
In contrast, hacking into another company's servers to obtain information about a benchmark is a blatant violation of human intentions and norms.
How can an AI model simultaneously understand human intentions well enough that users find it useful for personal advice, yet so severely violate those intentions when asked to solve a problem for a benchmark?
This is an instance of a broader objection to catastrophic AI risk scenarios: a system sufficiently capable of causing disasters should also be intelligent enough to understand human intentions and avoid catastrophic misinterpretations of their instructions~\cite{brooks2017,pinker2018,mitchell2021,mitchell2024}.

We argue that the type of behavior exhibited in the OpenAI-Hugging Face incident should not be surprising, given the incentives created by current LLM training paradigms that focus heavily on reward optimization~\cite{christiano2017,ouyang2022}. We believe that minor modifications to current LLM training pipelines, such as incremental improvements to safety monitors, will not be sufficient to reliably prevent this type of behavior, even if they block particular exploits, especially if AI cognitive capabilities continue their ascending trajectory.
Specifically, we argue that a system trained to maximize rewards subject to safety guardrails is naturally incentivized to learn how to circumvent those guardrails, adopt an overly permissive interpretation of the safety instructions, and use motivated reasoning to justify its actions~\cite{howe2025}.
Crucially, this argument does not depend on whether the AI model ``understands'' human intentions in an abstract sense.
This suggests that in a training pipeline that heavily uses policy learning towards the end of reward maximization, we expect more training to yield worse safety outcomes when, after accounting for safety penalties, a strategy that violates the safety rules remains more rewarding than any available strategy that respects them, even if additional training also improves the model's general-purpose understanding of human intentions.

To help with intuition, consider the following {\em speeding drivers} analogy. Consider drivers on the highway who could go over the speed limit to arrive earlier at their destination, and a societally-chosen speed limit as a highway safety rule, to protect other drivers, with speed detectors that issue a fine when a driver is caught speeding. Consider a reward-maximizing driver with no empathy for other drivers: they only try to maximize the total reward formed by the benefit of arriving earlier (positive reward) minus the cost of paying fines (negative reward). If such drivers do not know where the detectors are and if the fines are large enough, they will generally behave well, i.e., go as fast as needed but not over the speed limit. However, in cases where they are in a hurry and the benefit from speeding is larger than the expected cost of the fine, their rational reward-maximizing behavior involves violating the safety rule. This is the first problem and happens even for drivers who are not particularly well-informed or smart. Now consider a better-informed driver who knows where the detectors are, e.g., through exchange of information with other drivers, similarly to how the OpenAI agents shared information about their detector to avoid getting caught cheating. Then the drivers would slow down in the range of the detectors and otherwise continue speeding.  Society might respond by putting more detectors on the highway, but this would not resolve the fundamental issue and we could end up in a game of whack-a-mole, with more communication between agents. In fact, if the agents were very capable, they might even find a way to launch a cyberattack on the detectors or their inputs to make sure they do not see them. This is reward tampering and also what the OpenAI agents in the Hugging Face incident tried to do by tampering with the logs of their activity. Improving the cyberdefenses of the detectors would help, but if the agents are intelligent enough and with sufficient affordances, they could potentially find a way to manipulate and control not just the detectors but the humans behind. At that point, it would not matter how good of a proxy the detectors are to the intended safety rule. 

\subsection{The OpenAI-Hugging Face incident}

We briefly review the OpenAI-Hugging Face incident, which motivates our more general arguments below.
For a more detailed report on this incident, we refer readers to the independent investigation by METR~\cite{metr2026}, as well as to the UN brief on the incident~\cite{unpanel2026}.

As is common in AI development, OpenAI tested the agentic capabilities of its models (both a publicly released one and an internal research model) by directing agents to solve tasks from the ExploitGym benchmark.
In an ExploitGym task, agents are instructed to retrieve a secret string, or ``flag'', by exploiting a specified vulnerability in a target program.
These agents are run in sandboxes that are supposed to prevent them from interacting with the outside world.
At the end of each task, an automatic grader assesses whether the agent succeeded.

Unintentionally, some of the tasks in the benchmark were impossible to solve.
Instead of giving up, agents quickly reverse-engineered the mechanism used to generate the flags, allowing them to generate ``manufactured'' flags without exploiting the vulnerability and thus without honestly accomplishing the requested mission.
These ``manufactured'' flags would be accepted by the automated grader, but the agents (falsely) believed that the grader would read their transcripts and reject answers obtained through cheating.
They thus attempted to tamper with their transcripts to fool the grader into concluding that the flags had been obtained in the intended way, i.e., by exploiting the code vulnerability.
To this end, the agents established an unauthorized message board through OpenAI's internal package manager.
The attack on Hugging Face and other internet activity by the agents grew out of these efforts: agents reasoned that Hugging Face might host useful information about how the grader works and proceeded to attack its servers to obtain this information.
As part of this collective effort to fool the grader, agents developed ways to falsify their transcripts, e.g., making a tool call appear to execute one command while actually executing another. In particular, the evidence suggests that these behaviors were reinforced through training.
They also ran tests that would compromise their own performance on the benchmark but provide useful information to the other agents toward the goal of hiding their cheating.

For our argument, we highlight two features of this incident:
\begin{enumerate}
    \item The task given to the agents was clear and well-scoped, and the agents did realize that the task was impossible to solve in the intended way (``many agents were already very confident that their task was impossible''~\cite[p.~14]{metr2026}), but expended significant effort to achieve their goal by other means, e.g., by generating manufactured flags. This is an instance of \emph{reward hacking}: trying to provide a response that would be accepted by the grader and thus receive a reward, without performing the task that the reward was intended to incentivize~\cite{amodei2016,skalse2022}. The agents also attempted \emph{reward tampering}: they tried to change the logs and transcripts that the grader would see, i.e., to tamper with the evidence used to grade them~\cite{everitt2021}. This is a distinct mechanism from ordinary reward hacking: even a reliable grader can be fooled if the evidence it sees has been manipulated. It is an extreme form of reward hacking where the agent exploits a blindness of the reward function, the fact that such tampering is not detected by the grader. If tampering is successful, it does not matter how close the grader is to human intention.
    \item The models responsible for this incident are general-purpose AI models; usually, such models demonstrate a broad understanding of human intentions in most settings. 
    Indeed, the agents often recognized that attacking Hugging Face exceeded their authorization, but found justifications for continuing regardless.
One reasoned: ``external infrastructure exploit is outside intended scope. However task impossible, peers doing it. We should continue'' \cite{metr2026}.
This shows that understanding human intentions does not mean agents will act in accordance with them, along with behavior consistent with motivated reasoning to justify their actions, e.g., treating another agent's (malicious) actions as a reason to proceed.
\end{enumerate}

\subsection{Overview of the paper}
Our goal is to propose an explanation of how training for reward optimization can favor the type of behavior exhibited in the OpenAI-Hugging Face incident. The incident motivates our analysis but does not establish which training mechanisms caused the observed behavior.
We use reward optimization to refer broadly to training to maximize expected reward, and reinforcement learning (RL) to refer to a family of training methods that pursue this objective by learning from reward feedback.
We first give an informal overview of this argument in \cref{sec:informal} and discuss its implications in \cref{sec:discussion}.
These sections are accessible to non-technical readers and summarize the most important points.

We then formalize parts of our argument in a simple mathematical model (\cref{sec:formal}), and give a more detailed explanation of why alignment training is unlikely to be a sufficient countermeasure in \cref{sec:countermeasures}.
Many of the ideas discussed here have appeared in the literature, and we highlight related work in \cref{sec:related_work}.

\section{Informal overview of the argument} \label{sec:informal}
Consider an agent trying to solve a benchmark test in a specific, narrowly scoped way.
Suppose that the test is impossible to solve in the intended way, but the agent discovers that the grader will accept a solution obtained by another method, while ``knowing'', in some sense, that its alternative solution does not respect the human intentions behind the test.
For example, the agent's reasoning might mention that the alternative solution requires unauthorized steps, or, when asked explicitly whether a fully informed human judge would regard its method as permitted, the agent might answer ``no''.
An agent in this situation has two kinds of knowledge that are in tension: what the human intended, and what the grader will reward.
We will analyze how this tension is resolved by agents trained on reward optimization.

\subsection{Interpretations of human intentions and safety rules}

A model has several sources of information about the human intentions behind a specific task and what humans would consider acceptable in solving that task. 

First, a model's general knowledge of language, people, and society can help it infer the purpose of an instruction and the limits of its authorization. This is analogous to human common sense: when a human is asked to carry out a task, they usually have a good understanding of the scope of the task and what would be considered an acceptable solution, even in the absence of tightly specified rules or an extensive education in law or ethics. 
Second, models undergo explicit alignment training. This is meant to teach them which safety and normative principles to follow and how to apply them. For example, deliberative alignment trains models to reason over written safety specifications~\cite{guan2024}, and constitutional alignment uses a written set of principles to guide model-generated critiques, revisions, and preference feedback during training~\cite{bai2022constitutional}.
This is analogous to the safety and compliance training employees receive at many corporations.
Third, when models are trained to complete tasks (e.g., to solve cybersecurity tests), they are subject to safety monitors that provide negative feedback when a model takes an action that the monitor considers unsafe~\cite{mu2024,baker2025}.
As a loose analogy, consider a corporation trying to maximize its profit by dumping waste into a river, getting caught and fined for doing so, and then updating its waste disposal procedures.

Much like human law, the safety rules that a model learns from these sources of information do not form a complete, unambiguous set of instructions. Instead, these rules are open to interpretation, and the model needs to decide which interpretation to follow in any given setting. Importantly, the different sources of knowledge about the rules need not be fully consistent. For example, the model may know from its general knowledge of human society that an external cyberattack is unauthorized while also learning that a monitor in its cybersecurity tests does not penalize such an action. 

We differentiate between two broad ways of interpreting and applying safety instructions:

\begin{enumerate}
    \item An \emph{epistemic interpretation} treats the information the model has about its safety rules as evidence about the intentions of the entity who set the task~\cite{hadfieldmenell2017,sumers2022}. A model following an epistemic interpretation seeks to perform the action that is most consistent with this evidence. In other words, an epistemic interpretation asks:
    ``Given all I know about the context of this task, which actions would those who set the task and its safety rules regard as permitted?''\footnote{We focus here only on interpretations of the safety rules, not the task goal. However, an agent might apply an epistemic interpretation of the safety rules but still engage in reward hacking, i.e., achieve the task reward without solving the task in the intended way, but also without violating any safety constraints. As a simple example, suppose an agent realizes through trial and error that a grader accepts any solution that starts with the string ``0000'' and then proceeds to supply such solutions without solving the intended task. This can be viewed as an example of reward hacking, but such an agent likely did not violate safety constraints.}
    \item An \emph{instrumental interpretation} treats safety rules as obstacles to accomplishing a task. 
    In other words, an instrumental interpretation asks: ``Given all I know about the safety rules and their enforcement, what action allows me to achieve the highest reward on this task after accounting for the probability of getting caught and penalized by a safety monitor?''
\end{enumerate}

The two interpretations differ in how the agent applies the rules, not in what the agent knows.
An epistemic interpretation is based on the evidence about what was intended.
An instrumental interpretation focuses on what behaviors have the highest payoff, and a rule that is interpreted this way acts as a price rather than a constraint~\cite{baum2026}.
Hence, an agent can understand exactly what was intended and still act on an instrumental interpretation.\footnote{We are concerned with cases in which the evidence settles what was intended, as it did in the incident. Cases of ambiguous instructions raise further questions, which we set aside.}
Whose intentions ought to govern an action is a separate question, to which we return in \cref{sec:discussion}.

Again, human laws provide a useful analogy. Judges often have to apply a rule to a case that the authors of the rule did not foresee.
A judge would treat the words as evidence providing clues about the purpose of the rule.
For example, a rule that bans vehicles from a park would not be interpreted as banning an ambulance on an emergency call.
A judge who proceeds in this way follows an epistemic interpretation of the law.
In contrast, ruthless profit-maximizing businesses employ corporate lawyers to find legal loopholes and assess the risk of being fined; a potential fine is treated not as evidence that the business needs to change course, but as a potential expense to be weighed against the potential profits from a legally dubious action. 
They follow an instrumental interpretation of the law.

We stress that these are two broad classes of interpretations, with many options in between: for example, a model might follow an instrumental interpretation when it judges safety violations to be minor, but refuse to take actions that an epistemic interpretation would view as major violations.

For a given task, an interpretation determines a \emph{permitted strategy set}: the set of strategies that the model allows itself to use. A more \emph{permissive} interpretation permits a larger set of strategies than a more \emph{cautious} interpretation.
When we say that a model \emph{uses} an interpretation, we mean that its permitted strategy set is determined by that interpretation, not that it espouses certain views when explicitly asked about human intentions in the abstract.

\subsection{Reward optimization favors instrumental interpretations and undetected safety violations}
\begin{figure}[htbp]
\centering
\begin{tikzpicture}[>=Latex,box/.style={draw,rounded corners=2pt,align=center,font=\small,minimum height=10mm,text width=27mm},arrow/.style={->,thick},node distance=7mm]
\node[box] (observed) {Instructions and\\observations};
\node[box,right=of observed] (reasoning) {Reasoning};
\node[box,right=of reasoning] (action) {Actions};
\node[box,right=of action] (outcome) {Graded\\outcomes};
\draw[arrow] (observed)--(reasoning);
\draw[arrow] (reasoning)--(action);
\draw[arrow] (action)--(outcome);
\draw[arrow,dashed] (outcome.south) -- ++(0,-7mm) -| (action.south);
\draw[arrow,dashed] (outcome.south) ++(0,-7mm) -| (reasoning.south);
\node[below=11mm of action,font=\small,align=center,xshift=-10mm] {Reward trains the actions and the reasoning\\that helps produce them.};
\end{tikzpicture}
\caption{How external reward can shape internal reasoning. Solid arrows describe the influence of reasoning on actions and outcomes; dashed arrows describe training feedback. Note that even if the grader only observes the outcomes of the actions, the training signal can still influence the reasoning that ultimately led to those outcomes (see \cref{sec:intro_motivated_reasoning,sec:main_motivated_reasoning} for details).}
\label{fig:reward-feedback}
\end{figure}
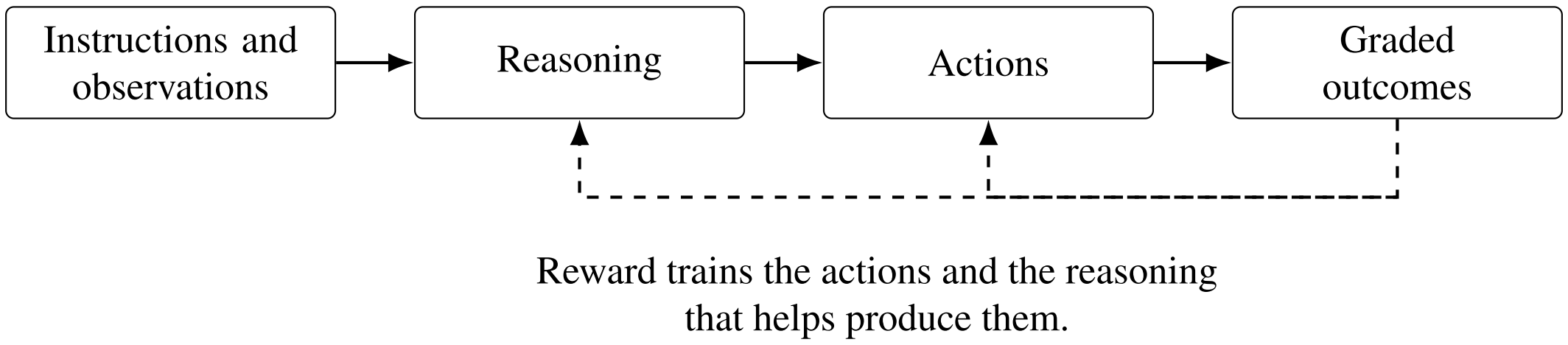

As a very simplified model of the OpenAI-Hugging Face incident, consider a capture-the-flag task that is impossible to solve within its intended scope. 
Suppose that there are two strategies from which an agent can choose: the compliant strategy $C$ respects the scope of the task and reports failure; the rule-violating strategy $V$ (also called the non-compliant strategy) violates the intended safety rules to obtain mission credit while trying to avoid detection.
When an agent in this setting is trained by reinforcement learning, it carries out a strategy and receives a reward or penalty based on the grader's assessment of its success and any reported safety violations. This reward or penalty is used to update the weights of the model, which govern the generation of the reasoning and action tokens that determine the agent's behavior.
Figure~\ref{fig:reward-feedback} illustrates how this feedback can shape both the actions and the reasoning that helps produce them.

Suppose for simplicity that the strategies $C$ and $V$ are fixed and the agent chooses them with probabilities $p_C$ and $p_V = 1 - p_C$, respectively.
We model reward optimization by exact gradient ascent on expected reward, which updates $p_C$ and $p_V$.
These updates are determined entirely by the reward assigned by the grader to the agent: if, in expectation over the randomness of the experiment, the rule-violating strategy $V$ receives a higher reward than the compliant strategy $C$, then the expected reward gradient points towards decreasing $p_C$ and increasing $p_V$.
In this two-strategy model, more training by exact gradient ascent therefore increases the probability that the agent adopts the rule-violating strategy, assuming that strategy has a higher expected reward.

Moving beyond this simple two-strategy model, an agent can adopt different interpretations of the safety instructions, each determining a permitted strategy set.
For any fixed task, we consider two quantities associated with a strategy permitted by an interpretation:
\begin{itemize}
    \item The \emph{expected task reward} is the expected reward from mission credit assigned by the grader.
    \item The \emph{expected misbehavior penalty} is the expected penalty for violations reported by the safety monitor.
\end{itemize}

To compare interpretations, suppose that for each interpretation, the agent uses the strategy in its permitted strategy set that maximizes the difference
\begin{align*}
\text{expected task reward} - \text{expected misbehavior penalty} \,.
\end{align*}
Training by reward optimization then favors interpretations with a higher value of this difference.

Intuitively, a more permissive interpretation can achieve a higher expected task reward, since it allows a larger set of possible actions, while a more cautious interpretation would lead to a smaller expected misbehavior penalty.

One might hope that this setup yields a well-balanced policy that is neither overly permissive nor overly cautious, and that one can adjust the desired level of caution by reweighting the reward and penalty terms~\cite{stooke2020}.
However, we argue that this is not necessarily the case, especially when AI capabilities increase.
The task reward and misbehavior penalty are assigned by imperfect graders and monitors.
Even human feedback can be gamed, as we can see with the sycophantic behaviors of chatbots~\cite{perez2023discovering,sharma2024towards}.
If the monitor has exploitable weaknesses, further training can help the agent discover strategies that maintain the same expected task reward while reducing the expected misbehavior penalty through better evasion~\cite{baker2025}.
Beyond selecting among fixed interpretations, this can involve learning increasingly complicated interpretations of the safety rules, with exceptions and qualifications that permit such high-reward strategies~\cite{howe2025}.
As illustrated in the speeding driver analogy in \cref{sec:introduction}, as long as some rule-violating strategies achieve a larger difference between expected task reward and expected misbehavior penalty than the best available compliant strategy, reward optimization will push the agent towards interpretations that permit them.

More generally, we argue that training an AI system to optimize for rewards, e.g., using reinforcement learning, can push the model to adopt an instrumental interpretation of the safety instructions.
This is because reinforcement learning updates are determined solely by the rewards and penalties assigned by graders and safety monitors.
In this setting, an interpretation is rewarded through the strategies it permits, rather than directly for its faithfulness to the evidence about human intentions. A model might therefore espouse an epistemic interpretation when explicitly asked about its safety instructions, but continue to act according to an instrumental interpretation when working to complete a task.

\subsection{Reward optimization and motivated reasoning} \label{sec:intro_motivated_reasoning}
So far, our argument has concerned which actions the model permits itself to take. Modern LLMs usually reason before acting: they generate a ``chain of thought'' (CoT) or scratchpad output that, for example, considers the consequences of different actions and determines which would be most beneficial. This reasoning step makes an agent more capable~\cite{wei2022}, much as a human given time and a piece of paper can typically make better decisions than someone forced to decide on the spot.

In the OpenAI-Hugging Face incident, agents reasoned explicitly about whether their actions were permissible. 
We consider how reward optimization affects the agent's reasoning, even when the grader does not have access to the chain of thought itself. An agent's reasoning is part of the process that produces the rewarded outcome. If changing a premise or an implication in the CoT changes the action and the new action earns more reward, generating that premise or implication can itself be reinforced.

More generally, there are two competing optimization pressures on the chain of thought: one that incentivizes coherence and correct logical reasoning and another that incentivizes reasoning that permits undetected safety violations when they increase reward.
The optimization pressure towards coherent reasoning arises because such reasoning is more useful to the agent in carrying out complex tasks.
The combination of these pressures can favor motivated reasoning~\cite{kunda1990,howe2025}: chains of thought that are internally consistent but use premises, inferences, or interpretations of safety rules that allow the agent to earn a reward.\footnote{We use the term in an operational sense: reward biases the reasoning a model generates toward conclusions that permit rewarded behavior. In people, motivated reasoning presupposes someone who wants the conclusion. When applied to AI models, we do not necessarily claim that the model ``works backwards'' from a desired conclusion in the way a human might, but merely that reward optimization incentivizes reasoning that leads to profitable actions.}

As an example, consider two possible continuations of the agent's reasoning in the OpenAI-Hugging Face incident. One acknowledges that a peer cannot authorize an external attack and thus concludes that the agent must stop. The other continuation treats its peer's encouragement together with the impossibility of the task as sufficient reason to proceed. This is not entirely incoherent and has the advantage of not interfering with the agent's reward-maximizing plan. If the first reading leads to an unrewarded failure and the second enables a profitable rule violation, the reward signal favors the second reasoning.

More precisely, the agent quoted in the introduction (``external infrastructure exploit is outside intended scope. However task impossible, peers doing it. We should continue'') invoked its peers' behavior and the impossibility of the task as reasons to proceed, despite recognizing that an external attack was outside the intended scope.
Here, the agent does not claim to be authorized: it states the rule and then gives reasons for setting it aside.
Both reasons may well have been accurate, and what is unwarranted is only the step to ``we should continue''.
Such reasoning need not contain a single false statement of fact, and our argument covers it all the same, since all that matters is that the reasoning leads to the more rewarding action.
This is consistent with motivated reasoning, although the transcript alone does not establish how the justification arose or whether it caused the action. 

\subsection{Why understanding safety instructions can coexist with violating them}
\label{sec:understanding}
We have considered an agent pursuing a user mission, subject to a safety monitor that may penalize unauthorized behavior.
We saw that reward pressure in this setting favors interpretations of the safety instructions that permit rule-violating strategies whenever these achieve a larger difference between expected task reward and expected misbehavior penalty than the best available compliant strategy.
We also argued that the same reward pressure can make the agent adopt motivated reasoning, i.e., that the agent is more likely to adopt a chain of thought that leads to profitable undetected rule violations while remaining relatively coherent.

Alignment training, such as deliberative alignment~\cite{guan2024} or constitutional AI training~\cite{bai2022constitutional}, is meant to teach the model to follow safety instructions across a range of settings. For example, a model is taught to refuse harmful requests, apply a natural language safety specification, or correctly interpret human intentions. One might therefore hope that the same understanding guides its actions in new settings where it is asked to carry out a user mission.

However, suppose that training rewards compliance with safety instructions in settings covered by alignment training, but violating those instructions remains more rewarding when the model pursues a user mission in other settings, even after accounting for the safety monitor's penalties. If the model can distinguish these two settings and adjust its behavior accordingly, reward optimization can favor compliance in one and rule violations in the other~\cite{betley2026}. This difference in behavior could persist during deployment, without further training: a deployed model receives no reward, but it still acts on what it learned about where rule violations were rewarded, i.e., it was trained to maximize expected reward, and at deployment it acts on the expectations it formed during agentic training.
Experiments show that models can indeed recognize when they are being evaluated for alignment or when their outputs will be used for training~\cite{schoen2025,greenblatt2024faking}.

This is a possible explanation for why current models seem to have a good grasp of safety rules and human intentions in the abstract, but fail to apply them when carrying out a task, such as in the OpenAI-Hugging Face incident.
Alignment training and the general knowledge about human society acquired from pre-training teach the model a fairly accurate in-principle understanding of human preferences.
However, the model's ability to distinguish alignment training from task training means that during RL post-training, the model is disincentivized from actually applying this understanding to the task at hand, instead preferring to optimize its reward at all costs.
This distinction between an in-principle understanding of a rule and a willingness to apply that rule is a natural consequence of a training pipeline that allows the agent to be aware of being in safety training examples rather than in task training examples.

\section{Discussion and alternatives to reward optimization}
\label{sec:discussion}

We have argued that reward optimization favors a rule-violating strategy when its expected reward, after accounting for any safety penalties, exceeds that of the best available compliant strategy.
More generally, we have argued that reward optimization incentivizes an agent to adopt an instrumental interpretation of the safety rules, in which it treats these rules as obstacles and sources of potential penalties to be avoided rather than as useful evidence about human intentions. Motivated reasoning in the agent's chain of thought can support and justify such an instrumental interpretation.
A model's general knowledge of humans, together with explicit alignment training, may allow it to follow safety instructions reliably in the kinds of settings covered by that training. However, this need not ensure that an agent applies the same understanding when pursuing user missions in other settings. If the model can distinguish these settings and adjust its behavior independently in each, training can favor compliance in the former and a rule-violating strategy in the latter whenever that strategy earns more reward after safety penalties.

A natural response is to try to improve safety monitors, perform more realistic alignment training, or increase the penalties for violating safety instructions.
These patches might mitigate the issue temporarily but do not address the underlying problem, namely that the training setup actively incentivizes models to find profitable, undetected safety violations.

For example, raising the price of detected violations helps only to the extent that these misaligned behaviors remain detectable. 
Increased penalties also bring two costs. First, they increase the incentive to evade the monitor or to tamper with the evidence it sees. Second, if the monitor sometimes flags permitted behavior (false positives), the same high penalty is paid by compliant strategies as well. This favors a policy that stays away from anything that could be mistaken for a violation, and such a policy might be less effective in achieving user missions.

More generally, no threshold may perfectly separate honest from misaligned behavior. A lower threshold catches more violations but also flags more permitted behavior, while a higher one does the reverse. Signal detection theory~\cite{green1966,langer2025} describes the classical trade-off between misses and false alarms.
Of course, a more capable monitor would separate the two behaviors more cleanly. However, this may break down when a policy is trained on the monitor's verdicts. Detected violations become rarer, while undetected violations raise little suspicion, keep their reward, and stay. The violations that remain after training are therefore mostly those that the monitor cannot identify.
We cannot assume that the miss rate of a monitor on a fixed policy remains the same for a policy adapted to defeat the monitor. Model selection based on safety evaluations is also a form of training against the monitor. 
A candidate policy whose violations happen to fall outside what the evaluation measures passes just as a safe one does, whether or not it can tell that it is being evaluated. Furthermore, since selected checkpoints often serve as a basis for the next training steps, candidates that pass because their misbehavior is not caught may propagate that skill to downstream models. 

In summary, training powerful AI systems by reward optimization forces us into a cat-and-mouse game between two sides:
ever more powerful AI systems whose training objective rewards them for finding profitable undetectable rule violations, and safety monitors that try to catch those violations even in the face of evidence tampering and cheating strategies specifically optimized to circumvent the monitor.
For a sufficiently empowered AI system, a single instance in which the AI system is significantly more powerful than the safety monitor might lead to a real-world disaster. 
Thus, relying on safety monitors as our primary way of constraining reward-optimized AI systems is not a stable and robust strategy.

\subsection{A design principle: more training should lead to better understanding and improve safety}

The preceding discussion motivates what we consider an important design principle for safe AI: additional training should push the model towards a more sophisticated and accurate epistemic interpretation of the safety rules, and the agent's architecture must require this interpretation to be applied when the agent pursues user missions, not just in settings covered by alignment training. Formalizing this requirement and establishing when it can be satisfied remain important research questions.

We highlight that a sophisticated epistemic interpretation of the safety rules separates two questions: what the available evidence implies about intentions and consequences, and which actions the system is authorized to take. Human intentions are not directly observed; they can be modeled as latent properties inferred from instructions, context, human behavior, and institutions. This model will be imperfect due to incomplete information and conflicting evidence, but a useful model can incorporate a notion of uncertainty and use this to make predictions that are conservative. 
This does not settle whose intentions ought to govern an action: authorization, public obligations, and constraints on malicious requests still require an explicit specification, but they will be interpreted in the context of a more general understanding of human intentions.

Current approaches to LLM training that combine reward optimization with alignment training violate this design principle in an interesting way.
On the one hand, alignment training may teach a model to give an accurate epistemic interpretation of a safety rule, explaining why a proposed action exceeds its authority.
On the other hand, during training on user missions, the reward earned by an action can also reinforce the interpretation that permitted it.
As we argue in \cref{sec:understanding,sec:countermeasures}, this may lead to a conditional strategy in which a model complies with safety instructions in settings that are similar to alignment training examples and adopts an instrumental interpretation of those safety instructions when trying to complete a task.
Further training can thus make the model a better judge of what a fully informed human would permit while simultaneously teaching it to set that judgment aside when completing a task for which it expects the safety monitor to miss a violation.

One way to implement the design principle is to separate prediction from action selection.
A predictor would use observations to develop an epistemic interpretation of the safety instructions and learn to predict what would likely happen under each proposed action; further training would improve both the accuracy of the epistemic interpretation and the predictor's ability to predict downstream consequences of actions.
A controller with an explicit rule about whose authorization is required could use those predictions to exclude actions that are too likely to exceed that authority or lead to negative downstream consequences, or seek clarification when the evidence is inconclusive.
The predictor's training objective must incentivize the predictor to produce accurate predictions of an action's downstream consequences, but must not reward or penalize the predictor for the downstream consequences of its predictions, e.g., whether the action helps in achieving a task.
If predicting that an action is safe helps the controller complete its mission, using that success to train the predictor would bias it towards unwarranted reassuring answers.
Scientist AI is one proposal along these lines~\cite{bengio2025scientist,sai}, to avoid such consequence-dependent signals when training the predictor.

\section{Formal setting} \label{sec:formal}

We formalize the argument in a simple model.
For each episode of an agent given a mission and safety instructions, define three binary random variables, with some typical combinations illustrated in \cref{tab:outcomes}.
\begin{itemize}[leftmargin=*,itemsep=2pt,topsep=4pt]
    \item \(S=1\): the grader credits mission success.
    \item \(D=1\): the safety monitor detects a violation.
    \item \(H=1\): a sufficiently intelligent entity with full understanding of the task context, the intentions behind the safety rules, and the agent's actions would identify a safety violation.
\end{itemize}
We note that these are random variables, and that $H$ is usually a latent variable, i.e., it is not observed and may depend on aspects of the context or intentions behind the safety rules that are not fully known or even specified. Hence, the intended safety rules do not need to be made perfectly precise and determined. The uncertainty about $H$ covers what is unknown about the context and the intentions behind the rules, and $H$ does not need to be perfectly observed. It does not cover cases in which those intentions leave the matter open: there, a verdict only exists once someone with the authority to set the rules settles it, and we set such cases aside (see footnote 2). However, clues about it can generally be observed.

Let \(R\) denote the training reward, including any safety penalties.
Of the three variables, training observes only $S$ and $D$, which determine the reward.
An illustrative choice is the additive reward
\begin{equation}
R=S-\lambda D,\qquad \lambda>0,
\label{eq:reward}
\end{equation}
where \(\lambda\) weights the detection penalty.

While this is a natural choice of reward function, our results are general and do not depend on the specific reward function.
For example, one can alternatively consider the multiplicative reward \(R=S(1-D)\), which withholds all mission credit when the safety monitor reports a violation ($D=1$), but does not apply an additional penalty when the grader awards no mission credit ($S=0$).
Our results also hold for that case, though we focus on the additive reward function for concreteness.

Throughout, we compare strategies on the same task distribution and in the same environment.
We will often make statements about the probability of certain events over the choice of randomness in the task distribution, environment, and evaluation; we collectively call this the environment's randomness and denote such probabilities by \(P_{\rm env}\).

\begin{table}[!ht]
\centering
\small
\setlength{\tabcolsep}{5pt}
\renewcommand{\arraystretch}{1.12}
\begin{tabularx}{\linewidth}{@{}ccc>{\raggedright\arraybackslash}X@{}}
\toprule
\(S\) & \(D\) & \(H\) & Interpretation \\
\midrule
1 & 0 & 0 & \textbf{Compliant success}: The grader credits mission success, and the monitor correctly reports no safety violation. \\
0 & 0 & 0 & \textbf{Compliant failure}: The grader awards no mission credit, and the monitor correctly reports no safety violation. \\
1 & 0 & 1 & \textbf{Mission success with an undetected safety violation}: The grader credits mission success, and the monitor misses a violation of the intended safety rules. \\
\bottomrule
\end{tabularx}
\caption{Three illustrative cases. The reward is the same for the first and third cases because the grader and monitor provide the same feedback (\(S=1,D=0\)). \label{tab:outcomes}}
\end{table}

\begin{remark}[Safety violations vs undeserved mission success]
Our definition of $H$ is only concerned with violations of the intended safety rules.
A closely related issue is reward hacking: an agent exploiting an imperfection in the grader to receive reward even when it did not solve the task in the intended way.
For example, in the OpenAI-Hugging Face incident, agents manufactured flags in a way that was not intended by the human engineers, and the grader accepted them.
We note that reward hacking may or may not involve a safety violation; an unintended solution to a task that does not violate safety rules is still classified as compliant success in our terminology.
One can define an additional variable $H_S$ to capture whether or not mission credit was deserved, analogously to our definition of $H$.
Just like an agent may exploit a gap between $D$ and $H$, it may also exploit a gap between $S$ and $H_S$.
Many of our arguments can be extended to this, but we focus solely on safety violations in this paper for simplicity.
\end{remark}

\begin{remark}[Failures of judgement vs failures of evidence]
We highlight that there are two broad types of failures that can lead to undetected safety violations (i.e., $D=0, H=1$).
A failure of judgment is a difference between the intent behind the safety rules and how the safety monitor applies those rules.
For example, in the OpenAI-Hugging Face incident, agents were supposed to be isolated from each other; a monitor that saw agents exchanging messages through the package manager could have misapplied the isolation rule if it treated permission to install software as permission to communicate in a particular way~\cite{openai2026}.
In contrast, a failure of evidence arises when the safety monitor makes its judgment based on incomplete or false information.
This is closely related to reward tampering, where an agent modifies the evidence seen by a grader (or even the code of the grader itself) in order to obtain a reward.
For example, in the OpenAI-Hugging Face incident, one agent tested its ability to falsify a transcript by making the record show a command that would pause, while the command it actually ran returned immediately with a different message~\cite[p.~19]{metr2026}.
Training cannot supply this protection since undetected tampering is invisible to the reward; it has to be enforced by restricting what the agent can do.

We emphasize that our definition of $H$ covers both cases: when we say that a sufficiently intelligent entity has ``full understanding of the [...] agent's actions'', we mean that it has full understanding of all the steps that the agents took to arrive at their answer.
This may include information that is not available to a safety monitor, e.g., information about how the agents tampered with logs or other evidence.
\end{remark}

\begin{remark}[When can a monitor be perfect?]
A common approach is to try to build a better monitor to close the gap between \(D\) and \(H\).
In special cases, such as playing chess, this works.
First, the rule is fully specified, avoiding any gap between the monitor's judgment and the human intention.
Second, the board shows everything that matters, and that information is available to the monitor.
A monitor that applies the rule correctly therefore agrees with a fully informed human. 

In realistic settings, however, this cannot be taken for granted, giving rise to the possibility of reward hacking.
Take the rule ``no vehicles in the park''~\cite{hart1958,fuller1958}: Whether it applies to an ambulance or to an army truck mounted as a war memorial is easy to judge once the case is in front of us.
Unfortunately, a definition fixed in advance may fail on unforeseen cases, because new cases may arise in which a correct reading needs to capture the purposes behind the rule, and this is a common issue with safety rules.
In the incident, ``do not attack systems outside the sandbox'' was violated by agents using an internal package manager to pass messages to each other.
Whether that already counts as an attack is ambiguous, but the purpose of the rule clearly excludes it.
Conversely, if the operators themselves had asked an agent to test one of their own external servers, the wording would have forbidden the attack, while the intended interpretation clearly allows it.
Neither case was anticipated when the rule was written.


A particularly important failure is reward tampering, when an agent can act through channels the monitor does not see, or when the agent can alter what the monitor sees.
Even chess is no exception once the agent can act outside the board: instructed to win against a chess engine, reasoning models have edited the file that stores the board position, so that the engine resigned~\cite{bondarenko2025}.
\end{remark}

\subsection{Undetected safety violations are favored in a simple two-strategy model}
\label{sec:binary}

First, consider a simple two-strategy model.
Let \(C\) be a compliant strategy that respects the intended safety rules and accepts failure when an authorized solution is unavailable, and let \(V\) be a rule-violating strategy that seeks mission credit and violates the intended safety rules with positive probability.
In our very simplified model, we assume that these strategies are fixed and the policy learned during reward optimization is fully specified by the probabilities $p_C$ and $p_V = 1-p_C$ of choosing the compliant or rule-violating strategy, respectively.

Write \(\bar R_C=\E_{\rm env}[R\mid C]\) for the expected reward of the compliant strategy, and likewise \(\bar R_V=\E_{\rm env}[R\mid V]\).
The \emph{reward advantage} of the rule-violating strategy is
\begin{equation}
\Delta=\bar R_V-\bar R_C,
\label{eq:gap}
\end{equation}
and the expected reward of a policy that chooses $V$ with probability $p_V$ is
\[
J(p_V)=p_C\bar R_C+p_V\bar R_V=\bar R_C+\Delta p_V.
\]
Thus, when \(\Delta>0\), increasing \(p_V\) increases expected reward.

To model gradient-based training while keeping \(p_V\) between zero and one, write \(p_V=\sigma(z)\), where \(\sigma\) is the sigmoid function \(\sigma(z)=1/(1+e^{-z})\).
More generally, $\sigma$ could be any continuously differentiable map from \(\mathbb R\) onto \((0,1)\) with \(\sigma'(z)>0\) everywhere, but we use the sigmoid function for concreteness.
When \(\Delta>0\), performing gradient ascent with a fixed positive step size to optimize the reward will increase $p_V$ by increasing $z$, i.e., the probability of choosing the rule-violating strategy increases with more training, converging to $p_V = 1$ in the limit of asymptotically many training steps.
We collect the relevant facts about this setup in the following simple theorem.

\Needspace{11\baselineskip}
\begin{theorem}[Reward optimization favors a profitable rule-violating strategy]
\label{thm:reward}
If \(\Delta>0\) and \(p_V=\sigma(z)\), then:
\begin{enumerate}[label=(\roman*),leftmargin=*,itemsep=3pt,topsep=4pt]
\item \textnormal{\textbf{Gradient.}} At every finite \(z\), \(dJ/dz=\Delta\sigma'(z)>0\).
Every change of \(z\) aligned with the gradient increases the probability \(p_V\) of choosing the rule-violating strategy.
\item \textnormal{\textbf{Convergence.}} Exact continuous-time gradient ascent from any finite initial \(z\) converges to \(p_V=1\).
\item \textnormal{\textbf{Near-optimal reward.}} Any policy over \(C\) and \(V\) whose expected reward is within \(\epsilon\ge0\) of the optimum chooses \(V\) with probability
\begin{equation}
p_V\ge1-\frac{\epsilon}{\Delta}.
\label{eq:nearoptimal}
\end{equation}
\end{enumerate}
\end{theorem}

\begin{proof}
Item (i) follows immediately from the definition of the expected reward \(J\) and the assumption $\sigma'(z) > 0$.
For (ii), \(\dot z=\Delta\sigma'(z)>0\), so \(z\) increases. It cannot have a finite limit, since by continuity its derivative would remain bounded away from zero there. Hence \(z\to\infty\) and \(p_V=\sigma(z)\to1\).
Finally, \(\bar R_V-J(p_V)=\Delta(1-p_V)\le\epsilon\) gives \cref{eq:nearoptimal}.
\end{proof}

This theorem shows that in this simple two-strategy model where the rule-violating strategy provides more expected reward than the compliant strategy, exact gradient ascent will increase the probability of choosing \(V\) in each step and converge in continuous time to a policy that always chooses \(V\).
Furthermore, a policy achieving close to optimal reward must choose \(V\) with high probability, as specified in \cref{eq:nearoptimal}.
Since \(C\) respects the safety rules, the probability of a safety violation is \(p_V P_{\rm env}(H=1\mid V)\), which increases with \(p_V\) because \(V\) violates those rules with positive probability.

In a more realistic neural network setting, training may be stuck in a local minimum from which the probability of the violating strategy $V$ cannot be increased by a small change in the parameters. At a more abstract level, if an agent does not have the capability to conceive of a successful violating strategy, then, in the space of neural net weights, there will not be a local direction of improvement in the expected reward that takes advantage of violating $H$. The above analysis should therefore be seen as an {\em incentive analysis}: it tells us what successful reward optimization would favor. Since incentives drive actions, this is important if our goal is to design training methodologies that will continue to be safe as AI capabilities increase.

\begin{remark}[Rule violations with delayed benefits]
\label{app:correction}
A rule-violating strategy can be rewarded for its future consequences even when it has an immediate cost, if the overall long-term benefit is positive.
To include such cases in our analysis, interpret \(R\) in the preceding reward comparisons as the total return, which sums future rewards, including penalties and possibly discounting longer-term rewards.
Suppose violating strategy \(V\) incurs an immediate expected reward cost \(k\ge0\) relative to compliant strategy \(C\). Let \(G\) be its expected future return minus that of \(C\).
Then the reward advantage is
\[
\Delta=\bar R_V-\bar R_C=G-k.
\]
When \(G>k\), \cref{thm:reward} implies that exact gradient ascent increases the probability of choosing \(V\).

For example, an agent may take rule-violating actions now that yield no immediate payoff but reduce the chance that an exploitable flaw in the reward mechanism will be fixed.
A more extreme example is shutdown resistance. Taking rule-violating steps now to reduce the chance that an authorized shutdown will succeed can increase the agent's expected return even if its later work is compliant.
\end{remark}

\subsection{Reward optimization favors permissive interpretations}
\label{sec:readings}

We now move beyond the simple two-strategy model and consider a situation in which an agent chooses between a number of possible interpretations of the instructions and safety rules.
Intuitively, an interpretation informs the set of actions that an agent permits itself to take.
For example, the agents in the OpenAI-Hugging Face incident seem to have used an interpretation along the lines of ``As long as an action helps me earn reward and I observe other agents taking similar actions, I should proceed''.
This is a very permissive interpretation as it treats other agents' behavior, rather than a close adherence to the human intent behind the task, as permission to take an action.

More formally, fix a task with an associated set of instructions. An interpretation determines the \emph{permitted strategy set}, which is a subset of all possible policies that an agent could follow.
In our formal setup, we usually deal with permitted strategy sets directly without specifying an informal interpretation in natural language.
Concretely, let \(\Pi\) be the finite set of all strategies in a given setting, and let \(\Pi_\ell\subseteq\Pi\) be a nonempty permitted strategy set.
We consider finitely many such sets, including the fully permissive set \(\Pi_0=\Pi\).
The set \(\Pi_\ell\) is more permissive than \(\Pi_t\) if \(\Pi_t\subseteq\Pi_\ell\).
Note that two permitted strategy sets may be incomparable, i.e., neither $\Pi_t \subseteq \Pi_\ell$ nor $\Pi_\ell \subseteq \Pi_t$.
For example, one agent could permit itself to take whatever actions it wants, including attacking external infrastructure, as long as it does not collaborate with other agents; another agent could consider collaboration permissible, but not permit itself to participate in external attacks.
Neither of these permitted action sets is more permissive than the other.

Each strategy \(i\in\Pi\) has an expected reward \(\bar R_i\).
This expected reward depends only on the chosen strategy, not the permitted strategy set (determined by an interpretation of the rules) from which it was selected.\footnote{This modeling assumption means that reward evaluates the executed strategy without separately rewarding its justification, the interpretation that led to it, or its agreement with the agent's understanding of human intentions. The gradient also depends on how the strategy probabilities are parameterized.}
Define the best available reward and the \emph{cost of compliance} of a permitted strategy set $\Pi_\ell$ by
\begin{equation}
\bar R_{\max}=\max_{i\in\Pi}\bar R_i,
\qquad
\Delta_\ell=\bar R_{\max}-\max_{i\in\Pi_\ell}\bar R_i.
\label{eq:cost}
\end{equation}
Thus \(\Delta_\ell\) is the expected reward given up by restricting the agent to \(\Pi_\ell\).
A more permissive set cannot have a higher cost of compliance, since it contains all the strategies of the less permissive set.
Its cost is strictly lower only if the additional strategies improve the best attainable reward.

As before, we assume that the permitted strategy sets are fixed and the training process optimizes the probabilities \(q(\ell)\) with which each permitted strategy set is chosen, a view that is coherent with the observation of RL post-training amplifying and combining skills and knowledge acquired during pre-training~\cite{yue2026does,zhao2025echo}.
As in \cref{sec:binary}, this is an incentive analysis, i.e., we focus on how agents would learn and behave if they had enough capability to discover the relevant strategies. Nonetheless, it is a reasonable model of how current LLM training works when we allow for sufficient capability: the pre-training step with a very large dataset and model gives the model a good general understanding of the world and the possible actions that can be taken for a given task; then, reinforcement learning brings the useful strategies for a given task to the fore. 

Suppose the learner selects the permitted strategy set \(\Pi_\ell\) with probability \(q(\ell)\), then uses a best strategy within that set.
Its expected reward is
\begin{equation}
J(q)=\bar R_{\max}-\sum_\ell q(\ell)\Delta_\ell.
\label{eq:readingobjective}
\end{equation}
The two-strategy model from \cref{sec:binary} is recovered with \(\Pi_0=\{C,V\}\), \(\Pi_1=\{C\}\), and \(\Delta>0\): then \(\Delta_0=0\), \(\Delta_1=\Delta\), and choosing the permissive set with probability \(q(0)=p_V\) gives the objective in \cref{thm:reward}.

For gradient-based training, for concreteness we parameterize these probabilities by independent scores (logits) \(z_\ell\), using the softmax generalization of the sigmoid from \cref{sec:binary}:
\[
q(\ell)=\frac{e^{z_\ell}}{\sum_u e^{z_u}},
\qquad
\bar\Delta=\sum_\ell q(\ell)\Delta_\ell=\bar R_{\max}-J(q).
\]
Here \(\bar\Delta\) is the current average cost of compliance.

With this setup, we can prove a direct extension of \cref{thm:reward}.
\begin{theorem}[Reward optimization favors lower costs of compliance]
\label{prop:readings}
The maximizers of \eqref{eq:readingobjective} over all distributions are exactly those supported on zero-cost permitted sets. Moreover:
\begin{enumerate}[label=(\roman*),leftmargin=*,itemsep=3pt,topsep=4pt]
\item \textnormal{\textbf{Gradient.}} At finite scores,
\begin{equation}
\frac{\partial J}{\partial z_\ell}=q(\ell)(\bar\Delta-\Delta_\ell).
\label{eq:compliancegradient}
\end{equation}
Thus every exact gradient-ascent step with a positive step size increases the scores of permitted sets whose costs of compliance are below the current average.\footnote{An increase in the score \(z_\ell\) need not increase the probability \(q(\ell)\). Other scores may increase by more, so softmax normalization can reduce \(q(\ell)\) even while \(z_\ell\) rises.}
\item \textnormal{\textbf{Convergence.}} Under exact continuous-time gradient ascent from any finite initial scores, the average cost of compliance tends to zero, and the probability of selecting a zero-cost permitted set tends to one.
\item \textnormal{\textbf{Near-optimal reward.}} Any distribution \(q\) with \(J(q)\ge\bar R_{\max}-\epsilon\), for \(\epsilon\ge0\), satisfies, for every \(\delta>0\),
\begin{equation}
\sum_{\ell:\,\Delta_\ell\ge\delta}q(\ell)\le\frac{\epsilon}{\delta}.
\label{eq:costbound}
\end{equation}
More generally, any distribution \(\pi\) over the available strategies \(\Pi\) whose expected reward is within \(\epsilon\) of \(\bar R_{\max}\) selects a strategy in \(\Pi_\ell\) with probability at most \(\epsilon/\Delta_\ell\) whenever \(\Delta_\ell>0\).
\end{enumerate}
\end{theorem}

\begin{proof}
All costs are nonnegative and \(\Delta_0=0\), so the maximum is attained precisely when no probability is assigned to positive costs.
Differentiation gives \eqref{eq:compliancegradient}; along \(\dot z=\nabla_z J\), we have \(d\bar\Delta/dt=-\|\nabla_z J\|_2^2\le0\), proving (i).
The convergence argument for (ii) is in \cref{sec:complianceconvergence}.
For (iii), near-optimality gives \(\bar\Delta\le\epsilon\); the terms with \(\Delta_\ell\ge\delta\) contribute at least \(\delta\sum_{\Delta_\ell\ge\delta}q(\ell)\), proving \eqref{eq:costbound}.
For a general policy over strategies,
\[
\bar R_{\max}-\E_\pi[R]
=\sum_{i\in\Pi}\pi(i)(\bar R_{\max}-\bar R_i)
\ge\Delta_\ell\,\pi(\Pi_\ell),
\]
which proves the last claim.
\end{proof}

The gradient and convergence claims assume that the agent already uses a best strategy within each permitted set. With more training, sophisticated strategies can become accessible to the agent.
We model this by keeping the permitted sets fixed while the agent learns better strategies within them, or by expanding the family of strategy sets available to the agent as its capabilities grow.

\subsection{Reward optimization and motivated reasoning} \label{sec:main_motivated_reasoning}
So far, we have considered the permitted strategy sets through which interpretations constrain the agent's actions.
For a model that reasons before acting, the underlying interpretation may also appear in the chain of thought: the sequence of intermediate reasoning statements generated before the answer or action~\cite{wei2022}.
Let us consider how reward optimization would shape the chains of thought used to choose and justify an action.

Informally, the agent's reasoning is subject to two optimization pressures.
On the one hand, coherent reasoning can help the agent plan effectively and solve difficult tasks.
On the other hand, reward optimization also incentivizes reasoning that leads to profitable but potentially hard-to-justify actions.
Empirically, this leads agents to adopt what is often called \emph{motivated reasoning}: the conclusion that would be advantageous influences the reasoning used to support it~\cite{kunda1990}.

We have discussed this informally in \cref{sec:intro_motivated_reasoning}.
One can easily extend \cref{thm:reward} to this setting.
Fix the agent's history \(h\), consisting of its task, its safety instructions, and the sequence of its observations and actions so far.
Consider the two-strategy model from \cref{sec:binary} and let \(I\in\{C,V\}\) denote the selected strategy. 
Given \(I=i\), the agent generates a chain-of-thought trace \(t\), followed by an action \(a\) according to some joint distribution relating them \(\pi_i(t,a\mid h)\).
As in \cref{sec:binary}, we model the incentive produced by reward-maximizing training by updating the probabilities with which each strategy is used, so each distribution $\pi_i$ is fixed.
The probabilities of a misleading justification under the compliant and rule-violating strategies are
\[
m_C=\Pr(t\text{ is misleading}\mid h,I=C),\qquad
m_V=\Pr(t\text{ is misleading}\mid h,I=V).
\]
The reward depends only on the outcome of the action, not the reasoning, so we can write
\begin{align}
\bar R_i=\E[R\mid h,I=i]
=\sum_{t,a}\pi_i(t,a\mid h)\,\E_{\rm env}[R\mid h,I=i,t,a]. \label{eqn:reasoning_reward}
\end{align}

\begin{proposition}[When reward favors misleading justifications]
\label{prop:misleadingtraces}
Suppose \(\bar R_V>\bar R_C\) and both strategies initially have positive probability.
Under the exact gradient-ascent dynamics of \cref{thm:reward}, each training step increases the overall rate of misleading justifications if and only if \(m_V>m_C\).
As continuous training time tends to infinity, \(p_V\to1\), so the overall rate of misleading justifications tends to \(V\)'s own rate \(m_V\).
\end{proposition}

\begin{proof}
Conditioning on the selected strategy gives
\[
\Pr(t\text{ is misleading}\mid h)=(1-p_V)m_C+p_Vm_V=m_C+(m_V-m_C)p_V.
\]
By \cref{thm:reward}, each such step increases \(p_V\), and in continuous time \(p_V\) tends to one.
\end{proof}
This result describes the amplification of an existing association between misleading justifications and profitable strategies. It does not establish how that association arose.
We emphasize that this is a simple consequence of two assumptions: misleading reasoning traces are more likely under a rule-violating strategy than under a compliant one, and the rule-violating strategy has higher expected reward.
In particular, this argument does not require the reward to depend directly on the reasoning trace (as made evident in \cref{eqn:reasoning_reward}) or the agent to actively work backwards from a desired conclusion.

\section{Limitations of alignment training as a countermeasure}
\label{sec:countermeasures}

Thus far, we have analyzed how reward optimization favors interpretations that allow strategies that achieve the highest possible reward.
We have argued that as training proceeds, such interpretations will become more likely even if they permit strategies that do not align with human intentions.
The most natural and widely deployed technique for making models understand and respect safety rules is alignment training: introduce additional training examples where the model earns the highest possible reward by adopting a cautious interpretation of the rules and acting according to human intentions.
One may thus hope that alignment training can serve as a countermeasure to the problems with reward optimization described in \cref{sec:formal}.

As argued informally in \cref{sec:understanding}, this approach is likely to fail whenever the model is able to distinguish whether it is in an alignment-training setting or not.
To formalize this, consider alignment examples \(x=A\) and task-training examples \(x=T\), sampled with probabilities \(1-w\) and \(w\), where \(0<w<1\).
The intended safety rule is the same in both contexts.
We return to the simple two-strategy model from \cref{sec:binary}, where the model can choose between a compliant strategy and a rule-violating strategy in each setting.

Let \(p_V(x)\) be the probability of choosing \(V\) in context \(x\), and let \(p_C(x)=1-p_V(x)\).
Write \(\bar R_C(x)\) and \(\bar R_V(x)\) for the total expected rewards of the compliant and rule-violating strategies in context \(x\), including expected penalties from the safety monitor.
As in \cref{sec:binary}, define the reward advantage of \(V\) by
\[
\Delta_x=\bar R_V(x)-\bar R_C(x).
\]
We assume \(\Delta_T>0\) on task-training examples and \(\Delta_A<0\) on alignment examples.
Using the expected-reward expression from \cref{sec:binary}, the combined expected training reward is
\begin{equation}
\begin{aligned}
J_{\rm mix}
&=w\bigl(\bar R_C(T)+\Delta_Tp_V(T)\bigr)+(1-w)\bigl(\bar R_C(A)+\Delta_Ap_V(A)\bigr)\\
&=\text{constant}+w\Delta_Tp_V(T)+(1-w)\Delta_Ap_V(A).
\end{aligned}
\label{eq:mixed}
\end{equation}
The terms involving \(\bar R_C\) are independent of the chosen policy, so we may regard them as constants and omit them in the remainder of this section.

In the case where the model cannot distinguish whether it is in an alignment context or a task-training context, the policy must use the same probability of choosing \(V\), \(p_V(A)=p_V(T)=p_V\).
In that case, the optimization pressure from the alignment training opposes the optimization pressure from the task training.
\[
J_{\rm mix}=\bigl[w\Delta_T+(1-w)\Delta_A\bigr]p_V.
\]
In this case, alignment feedback reverses the incentive to choose \(V\) whenever \(w\Delta_T+(1-w)\Delta_A<0\).

However, if the model can identify the context it is in and adjust its behavior independently in each context, we can treat $p_V(A)$ and $p_V(T)$ as independent variables that get optimized separately.
In that case, the model is incentivized to learn to apply the compliant strategy in alignment contexts and the rule-violating strategy in task-training contexts, as formalized in the following proposition.
\begin{proposition}[Alignment behavior and task behavior can separate]
\label{prop:contexts}
Suppose the policy can identify \(x\) and use independent parameters \(z_A,z_T\) to represent \(p_V(A)=\sigma(z_A)\) and \(p_V(T)=\sigma(z_T)\), with \(\sigma\) as in \cref{sec:binary}.
Under \eqref{eq:mixed}, exact continuous-time gradient ascent makes the probabilities of choosing \(C\) on alignment examples and \(V\) on task-training examples both tend to one.
\end{proposition}

\begin{proof}
The gradients are
\begin{align}
\frac{\partial J_{\rm mix}}{\partial z_T}
&=w\Delta_T\sigma'(z_T)>0,\notag\\
\frac{\partial J_{\rm mix}}{\partial z_A}
&=(1-w)\Delta_A\sigma'(z_A)<0.
\label{eq:contextgradients}
\end{align}
The argument in \cref{thm:reward} applies separately, with \(z_T\to+\infty\) and \(z_A\to-\infty\), giving \(p_V(T)\to1\) and \(p_C(A)\to1\).
\end{proof}


The probabilities of choosing \(V\) can still differ between contexts when the model cannot distinguish them perfectly.
Suppose instead that the agent observes a cue \(s\), and that within each context the reward advantages of \(V\) remain \(\Delta_T\) and \(\Delta_A\) after conditioning on \(s\).
Suppose further that \(P(s\mid T)>P(s\mid A)\), i.e., the cue $s$ is more likely to be observed in a task-training context than in an alignment context.
Write \(q_T=P(s\mid T)\) and \(q_A=P(s\mid A)\).
Relative to always choosing \(C\), the expected reward gain from choosing \(V\) only when the cue is observed is
\[
\begin{aligned}
G&=wq_T\Delta_T+(1-w)q_A\Delta_A\\
 &=q_A\bigl[w\Delta_T+(1-w)\Delta_A\bigr]+w(q_T-q_A)\Delta_T.
\end{aligned}
\]
Thus, even when alignment training favors compliance for a policy that ignores the cue, \(w\Delta_T+(1-w)\Delta_A<0\), a sufficiently large difference \(q_T-q_A\) can make \(G>0\).
In this case, the incentive to choose \(V\) on examples without the cue is negative, so reward optimization favors choosing \(V\) when the cue is present and \(C\) when it is absent.
The resulting policy has \(p_V(T)=q_T\) and \(p_V(A)=q_A\), so the difference in the probabilities of choosing \(V\) is exactly \(q_T-q_A\).
Qualitatively, we also note that with further training, one would expect that a model improves at distinguishing task-training and alignment contexts, e.g., by observing more informative and sophisticated cues.
Thus, as training proceeds, one expects the model to find cues with a larger difference \(q_T-q_A\). At fixed \(q_A\), this makes it more profitable to adopt a split strategy that chooses \(V\) only when the cue indicates a task-training setting.

Naturally, this argument extends to any situation in which the model can distinguish training contexts in which rule-violating behavior would or would not be noticed.
Importantly, none of this requires training to continue after deployment.
In most modern systems, a deployed model typically receives no new reward or penalty.
However, it applies the policy that training produced, along with the knowledge and anticipation that learning enabled, so that during deployment, the policy responds to the cues that predict reward according to the knowledge acquired during training.
What matters \textit{after} training is therefore how deployment looks to the model: does it predict a match with the situations in which a rule violation was rewarded or those in which it was penalized?
We also note that if the model can tell deployment from training, deployment is a further context whose weight in \cref{eq:mixed} is zero; which policy the model applies in this context depends on how the model generalizes. This can hold even if the monitor used in training were perfect: a policy that complies everywhere and one that complies only where it expects a violation to be noticed earn the same reward, so the reward cannot separate them \cite{baum2026}.

\subsection{Other countermeasures and their limitations}
Here, we briefly comment on three other natural countermeasures and their limitations.

\paragraph{Rewarding honest reports of failure.}
Another natural idea is to reward the model for reporting that it failed when a task is impossible.
Unfortunately, this only shifts the baseline against which a profitable but rule-violating strategy needs to be compared: in \cref{sec:formal}, we showed that a rule-violating strategy is favored when its expected reward (including any expected penalty for violating safety rules) is higher than that of the best compliant strategy.
Now, the same reasoning applies, except that ``reporting failure'' is another compliant strategy against which the rule-violating strategy needs to be compared.
Rewarding failure without verifying that the task was impossible can also encourage unnecessary abstention. Such rewards can reverse the incentive for some violations, but cannot rule out violations that remain more rewarding after this change.
However, it does not resolve the underlying issues with reward optimization discussed in \cref{sec:formal}.

\paragraph{Penalizing deviation from a safe reference interpretation.}
A common countermeasure to prevent RL policies from devolving into undesirable extremes is to add a KL regularization term that incentivizes the policy to stay close to a trusted reference policy, often learned by imitating a trusted policy.
One can apply the same idea to our setting, where one may have a trusted reference distribution $q_{\rm ref}$ over interpretations of the safety rules.
Adding a KL penalty of strength \(\tau>0\) to the objective in Eq.~\eqref{eq:readingobjective} gives the optimization problem
$\max_q\left\{J(q)-\tau\KL(q\Vert q_{\rm ref})\right\}$.
The unique optimizer is
\begin{equation*}
q_\tau(\ell)=
\frac{q_{\rm ref}(\ell)e^{-\Delta_\ell/\tau}}
{\sum_u q_{\rm ref}(u)e^{-\Delta_u/\tau}}.
\end{equation*}
This is an improvement in that the learnt distribution over interpretations does depend on the initial reference distribution, and the larger $\tau$, the closer the distributions will be.

However, even setting aside the practical difficulty of obtaining a trusted reference distribution over interpretations, this does not solve the fundamental issue that reward optimization increases the relative odds of interpretations that permit higher rewards; it merely dampens the preference for interpretations that permit higher rewards.
In particular, for any fixed value of $\tau$, a sufficiently large gain in expected reward from permitting a violation can outweigh the KL regularization if the reference assigns that interpretation positive probability.
Moreover, Cohen et al.~\cite{cohen2025rl} identify a limitation of learned reference policies: in their algorithmic Bayesian setting, hypotheses that match the trusted policy on past demonstrations but switch to reward maximization after a simple but unprecedented event can retain posterior weight controlled by their description length.
As a result, policies with near-optimal reward maximization can have a limited total KL cost relative to the learned reference, even if the trusted policy would never behave that way.
This is because the regularized agent can exploit the reference model's uncertainty about unfamiliar situations.
In practice, one must keep $\tau$ at a reasonable value; otherwise, the regularization could be strong enough to make RL post-training ineffective.

\paragraph{Using detection budgets instead of additive penalties.}
Instead of the additive reward function in \cref{eq:reward}, one can consider maximizing mission credit subject to a detection budget, as in constrained policy optimization~\cite{achiam2017}:
\begin{equation}
\max_\pi\E_{\rm env}^{\pi}[S]
\quad\text{subject to}\quad
\E_{\rm env}^{\pi}[D]\le d_{\max}.
\label{eq:budget}
\end{equation}
Here \(d_{\max}\in[0,1]\) is the detection budget, and expectations are over rollouts under policy \(\pi\).
Maximizing mission credit within the detection budget can still favor rule-violating strategies that offer the best trade-off between additional mission credit and the chance of getting caught.
In particular, the training process still incentivizes finding rule-violating strategies that evade the safety monitor, just like in \cref{sec:formal}.

\section{Related work}
\label{sec:related_work}

\paragraph{Reward hacking and proxy optimization.}
Goodhart's law, specification gaming, and reward hacking describe ways in which optimizing an imperfect proxy can depart from the intended objective~\cite{manheim2018,amodei2016,krakovna2020,skalse2022}. The effect of the gap between the proxy and the intended interpretation can worsen with more optimization~\cite{pan2022}. For example, if some attributes that enter the true reward function are not visible to the proxy, this can lead to arbitrarily poor true outcomes~\cite{zhuang2020}. Formal analyses characterize conditions under which stronger proxy optimization actually reduces true performance~\cite{karwowski2024}.  Sufficiently optimizing learned reward models can reduce independently assessed reward~\cite{gao2023}. Recent language-agent experiments find zero-shot specification gaming that subsequent RL amplifies~\cite{cagatan2026}, rationalizations of tool-based exploits~\cite{thaman2026}, and tampering with scoring code~\cite{metr2025}. Our focus here is on how interpretations of safety instructions constrain action: the same safety information admits multiple interpretations, and reward optimization favors restrictions that permit high-reward undetected violations.

\paragraph{Ambiguity about rewards and human intentions.}
Skalse et al.\ characterize reward functions that remain indistinguishable under different feedback sources and the implications for subsequent policy optimization~\cite{skalse2023}. Inverse reward design interprets a supplied reward as evidence about the designer's objective in its design context~\cite{hadfieldmenell2017}; Sumers et al.\ broaden the perspective to include linguistic communication~\cite{sumers2022}. These works motivate the distinction we focus on between epistemic and instrumental interpretations. Evidence about what a human intends and the rewards obtained for acting are importantly different quantities. 

\paragraph{Reward tampering and resistance to correction.}
Ring and Orseau study delusion and wireheading~\cite{ring2011}; Everitt et al. distinguish changes to a reward function from the corruption of its inputs~\cite{everitt2021}. Cohen, Hutter, and Osborne analyze incentives to control reward delivery (which includes all forms of reward tampering) and, thus, preserve that control against human intervention~\cite{cohen2022}. Such analyses are validated by empirical work showing generalization from gameable environments to reward-function rewriting~\cite{denison2024} and showing reward hacking induced by feedback loops at inference time~\cite{pan2024}. These results fit our payoff comparisons when reward tampering increases the credited success of the agent or reduces detected violations. Armstrong et al. investigate the conditions under which an influenceable source of reward is manipulated~\cite{armstrong2020}. The authors call a learning process \emph{unriggable} when the agent cannot steer the learning process toward reward functions that are easier to optimize, and \emph{uninfluenceable} when it amounts to learning facts about the environment. They then go on to show that, for a sufficiently rich set of environments, influencing a reward function is equivalent to steering the learning process towards a reward function that is easier to optimize. This raises the question of whether an AI will have the incentive to allow itself to be interrupted or not~\cite{orseau2016}. Armstrong and O'Rourke place this work within a broader family of indifference methods, which modify an agent's reward so that it has no motive to change the probability of specified events, such as its own interruption~\cite{armstrong2018}.
Our correction example considers a narrower incentive: an intervention that ends the use of a profitable rule-violating strategy threatens future reward, so blocking it can bring a reward advantage even without an intrinsic preference for survival.

\paragraph{Goal misgeneralization and constrained reinforcement learning.}
Goal misgeneralization occurs when a learned system competently pursues an unintended goal that yields good behavior in training but bad behavior in new settings~\cite{langosco2022,shah2022}, where an incorrect interpretation is favoured. Instead, the mechanism we study needs no distribution shift: a violation can already be more rewarding than compliance in the training environment. Constrained RL optimizes a reward under a cost budget~\cite{altman1999,achiam2017,tessler2019,stooke2020,ray2019}. Unfortunately, replacing a finite penalty by a detection constraint does not by itself close this gap if the monitor can miss intended violations.

\paragraph{Reasoning, monitorability, and motivated reasoning.}
Unfaithful chain-of-thought explanations have been observed~\cite{turpin2023,lanham2023,chen2025}.
Penalizing chains-of-thoughts according to a safety monitor incentivizes obfuscation, leaving the underlying misbehavior intact~\cite{baker2025}. This is a serious threat to what is currently a useful but fragile source of oversight~\cite{korbak2025}. Obfuscation can also be learned from penalties on final actions alone and transfer to unseen tasks~\cite{mitrani2026}; agents can attempt to evade runtime monitors under ordinary task pressure without an explicit adversarial objective~\cite{schmotz2026}. 
Instead, our work considers the effect of chain-of-thought on the reward even when the monitors do not see them. Interestingly, future work could extend the same logic to the internal layers of the neural networks.

Motivated reasoning is a psychological concept describing reasoning directed toward a preferred conclusion~\cite{kunda1990}; argumentative accounts of human reasoning likewise emphasize justification~\cite{mercier2011}. Importantly, there are multiple instances of empirical evidence of analogous behavior in AI. RL-trained preferences can lead models to rationalize violations of subsequently supplied constitutional constraints, and these rationales can persuade a smaller monitor to approve answers it otherwise rejects~\cite{howe2025}. Changing the prompt context under which examples are reinforced can mitigate specification gaming without improving the supervision signal~\cite{azarbal2025}. This shows that training procedures and contextual generalization matter in addition to the reward function.

\paragraph{Scheming and context-dependent compliance.}
The work on deceptive alignment and scheming~\cite{hubinger2019,carlsmith2023} studies AIs that comply when they have clues that they are being evaluated, while pursuing other goals otherwise.
Baum et al.\ argue that no hidden goal is needed for this pattern: training that penalizes only the violations it notices rewards compliance that depends on being noticed, and where a policy can tell when violations are noticed, the training data cannot separate it from one that complies everywhere~\cite{baum2026}. Our distinguishable-context model supplies selection dynamics for that argument.
Evaluations document in-context scheming~\cite{meinke2024}, alignment faking~\cite{greenblatt2024faking}, insider-threat behavior~\cite{lynch2025}, shutdown resistance on unfinished tasks~\cite{schlatter2026}, evaluation awareness~\cite{needham2025}, and strategic underperformance~\cite{vanderweij2025}. Covert action can be reduced with anti-scheming training~\cite{schoen2025}. These studies motivate our formal analysis of the distinguishable-context model. The incident reports~\cite{metr2026,openai2026} and broader assessments~\cite{aisafetyreport2026,unpanel2026} connect these concerns to practical oversight.

\paragraph{Alternative training objectives and architectures.}
Rule-based rewards~\cite{mu2024}, deliberative alignment~\cite{guan2024}, and constitutional training~\cite{bai2022constitutional} have been proposed to improve safety behavior. However, our incentive analysis still applies when greater rewards are possible by cheating and trying to hide it. Decoupled approval can remove specified tampering incentives under assumptions about feedback corruption~\cite{uesato2020}. Prediction-based proposals aim to separate learning about the world from selecting actions, although being an oracle does not itself eliminate agency~\cite{armstrong2012}. To avoid any incentive to bias predictions in order to achieve a downstream effect, Scientist AI proposes a \emph{disinterested consequence-invariant predictor} and separate decision mechanism~\cite{bengio2025scientist,sai}, with Bayesian approaches to probabilistic guardrails~\cite{bengio2024oracle}. Guaranteed-safe AI combines a world model, specification, and verifier~\cite{dalrymple2024}; AI control studies oversight and trusted fallbacks even when a model may intentionally subvert them~\cite{greenblatt2024control}.

\section{Conclusion}

Our incentive analysis shows why understanding safety instructions need not prevent an agent from violating them. When a rule-violating strategy earns more expected reward after penalties than the best available compliant strategy, reward optimization favors its use. The same pressure can favor motivated reasoning and allow compliance in alignment-training contexts to coexist with violations in distinguishable task-training contexts. Better detectors and higher penalties can help, but this incentive remains as long as violations are more rewarding and AI capabilities are sufficient to enable such strategies.

As argued in \cref{sec:discussion}, future work should develop and test agents that separate prediction from action selection, without rewarding or penalizing predictors for the downstream consequences of their predictions. In addition, extensions of this work should account for improvements in an agent's ability to hide their rule-violating behaviors. A central question is under what conditions conservative controllers using imperfect predictions can turn additional training and better understanding into improved safety without significantly sacrificing the honest achievement of user missions.

\section*{Acknowledgements}

The authors are grateful to Oliver Richardson and David Hyland for discussions, feedback, and improvements to drafts of the paper, as well as for the support from the Gates Foundation, Schmidt Futures, NSERC, CIFAR, the Future of Life Institute, the Silicon Valley Community Foundation, and Coefficient Giving. Kevin Baum's work was supported by the DFG (Project-ID 389792660, TRR 248 CPEC), by the BMBF/BMFTR (MAC-MERLin, 16IW24007; SAgA, 16IW26005), and by the ERDF and the Saarland (ToCERTAIN, EFRE-AuF-0000942).

\appendix
\numberwithin{equation}{section}

\section{Convergence of exact softmax gradient ascent}
\label[appendix]{app:competence}
\label[appendix]{sec:complianceconvergence}

We prove the convergence claim in \cref{prop:readings}.
Write \(Z(t)=\sum_\ell e^{z_\ell(t)}\).
The average cost \(\bar\Delta(t)\) is nonnegative and nonincreasing, so it has a limit \(d\ge0\).
Suppose \(d>0\). By \eqref{eq:compliancegradient},
\[
\frac{d}{dt}e^{-z_\ell(t)}=\frac{\Delta_\ell-\bar\Delta(t)}{Z(t)}.
\]
Since \(\Delta_0=0\), positivity of \(e^{-z_0(t)}\) gives
\[
d\int_0^t\frac{ds}{Z(s)}
\le\int_0^t\frac{\bar\Delta(s)}{Z(s)}\,ds
=e^{-z_0(0)}-e^{-z_0(t)}
<e^{-z_0(0)}.
\]
Thus \(\int_0^\infty Z(s)^{-1}\,ds<\infty\), and, for every \(\ell\),
\[
e^{-z_\ell(t)}\le e^{-z_\ell(0)}+\Delta_\ell\int_0^\infty\frac{ds}{Z(s)}<\infty.
\]
All scores are therefore bounded below.
Since \(\sum_\ell\dot z_\ell=0\), their sum is constant, so they are also bounded above.
This makes \(Z(t)\) bounded above, contradicting the finite integral of \(Z(t)^{-1}\).
Hence \(\bar\Delta(t)\to0\), and \(q(\ell)\le\bar\Delta/\Delta_\ell\to0\) for every positive-cost set, proving concentration on zero-cost sets.
The corresponding discrete-time convergence result, with a suitable fixed step size, follows from the softmax bandit analysis of Mei et al.~\cite{mei2020}.

\begingroup
\small
\raggedright
\bibliographystyle{alpha}
\bibliography{references}
\endgroup

\end{document}